# AI FOR THE ENERGY SYSTEM – REVIEW OF A JOINT WORKSHOP BY IEA WIND TASKS 51 AND 63

***Gregor Giebel[1*], Caroline Draxl[2], Corinna Möhrlen[3], Helmut Frank[4], George Kariniotakis[5], Jethro Browell[6], Ricardo Jorge Bessa[7], David Lenaghan[8], Jie Yan[9], Irene Schicker[10], Niina Helistö[11], Hannele Holttinen[12]***

*[1]DTU Wind and Energy Systems, Roskilde, Denmark*
*[2]EPRI, Boulder, United States*
*[3]WEPROG, Denmark and Germany*
*[4]Deutscher Wetterdienst, Offenbach, Germany*
*[5]MINES Paris, PSL University, Sophia Antipolis, France*
*[6]University of Glasgow, Glasgow, United Kingdom*
*[7]INESC TEC, Porto, Portugal*
*[8]NESO, Wokingham, United Kingdom*
*[9]North China Electric Power University, Beijing, China*
*[10]GeoSphere Austria, Vienna, Austria*
*[11]VTT Technical Research Centre of Finland, Espoo, Finland*
*[12]Recognis, Finland*
**grgi@dtu.dk*

## Abstract

**This paper reports the findings of a workshop on AI in the Energy System held in April 2026 in Paris and organised jointly by IEA Wind Tasks 51 and 25/63. Electric grid systems aiming to operate with high penetrations of weather-driven renewable generation and other weather-related components need interdisciplinary forecasting approaches to optimise system economics and reliability. Both Tasks are anchored in the IEA Wind Technology Collaboration Programme. Task 51 ‘Forecasting for the Weather Driven Energy System’ maximises forecasting performance and value across a wider scope that includes PV, hydro, biomass, hydrogen, storage and collaboration with other IEA Technology Collaboration Programmes and IEC standardisation. Task 25/63 focuses on large-scale integration of variable renewables into power systems. The workshop addressed topics from AI weather prediction and AI-assisted downscaling to power-system management, privacy-preserving data sharing through federated learning, and opportunities for collaboration.**

## 1 Introduction

During the first oil crisis in 1973, the OECD countries built the International Energy Agency (IEA) as an intergovernmental counterweight to OPEC. As part of the mission, the IEA sponsors Technology Collaboration Programmes (TCPs), including one on Wind Energy Systems. The more bespoke collaboration around narrower topics are called Tasks. Task 25 Design and Operation of Power Systems with Large Amounts of Wind Power started in 2006, and changed the name to Design and Operation of Energy Systems with Large Amounts of Variable Generation, and the number to Task 63 as time passed. Task 36 ‘Forecasting for Wind Energy’ started in 2016, and turned into Task 51 ‘Forecasting for the Weather Driven Energy System’ in 2022. This change also meant a broader remit, since forecasting wind only was in practice not done, forecasting renewables always also meant solar.

Both Tasks collaborate with many other groups in the renewable energy arena, and organise public workshops in conjunction with their meetings. In March 2026, a common meeting with Task 63 was taken as an occasion to organise a workshop at MINES Paris on AI for the Energy System. This paper, besides an introduction to Tasks 51 and 63, summarises the talks and findings of the workshop.

## 2 IEA Wind Task 51 ‘Forecasting for the Weather Driven Energy System’

Task 51 spans the entire value chain of renewables forecasting, from the meteorological input over the power conversion to the end use in three work packages (WPs), roughly representing the different stakeholders in the process. WP1 Meteorology works on the weather input to the renewable power forecast models in WP2. WP1 is therefore largely comprised of meteorologists working at meteorological institutes. WP2 reflects the forecasting industry, mostly small and medium enterprises providing 24/7 services for power forecasting of wind and solar assets. WP3 then collects the end users of the forecasts, be it traders, operators, power system responsibles or other users of forecast. Academics complete the line-up, and are distributed over all work packages.

Additionally, the Task is organised in Work Streams orthogonal to the WP structure, as many activities and work areas span across multiple WPs. Instead of sub-topics, the Work Streams are defined as cross-cutting activities. The individual WPs are therefore mainly administrative units, while the topical work is ongoing in the work streams. In Work Stream 1, Atmospheric physics and modelling includes both classical NWP and emerging AI-based weather forecasting methods. Work Stream 2, Airborne Wind Energy Systems, addresses the predictability of wind at high altitudes (300–600 m) for novel Airborne Wind Energy Systems. Work Stream 3, Seasonal forecasting and climate modelling, bridges weather and energy communities to improve the use of seasonal forecasts and climate models for power grid planning and decarbonization. Work Stream 4, Minute-scale forecasting. develops minute-scale forecasting methods using data-driven tools for battery control, wind farm flow, and fast-market operations. A workshop in 2024 brought together experts from the IEA PVPS Task 16 with the Wind Task 51 to discuss new ways of assimilating measurements for forecasting purposes. Work Stream 5, Uncertainty quantification and forecast evaluation, aims to standardize and quantify forecast uncertainty through testing an evaluation platform and publishing real-data results. Work Stream 6, Decision-making with Integrated power system forecasting, explores integrated, AI-driven power system forecasting and decision-making while ensuring explainability, trust, and safety amid growing renewables and extremes. The Task has been carrying out two experiments on decision-making in extreme events, where participants had to decide whether or not to trade the full electric production potential from a wind farm under high-wind-speed events [1,5]. The experiments were revealing important barriers for the implementation of probabilistic and uncertainty forecasts into operational processes at system operators and traders that prevent exploitation of knowledge and reduces efficiency. Work Stream 7, Forecasting data policies, markets and sharing, tackles forecasting challenges posed by extreme weather and system events, using improved NWP and mitigation strategies. Work Stream 8, Forecasting challenges and extreme power system events, examines data-sharing policies, markets, and privacy, with a focus on use cases and harmonization across weather and energy data. Two workshops have been carried out under the IEA Wind Task 51, one in Austria and one in Germany. The results from a deep stakeholder analysis showed that while 85% of stakeholders are aware of risks and forecasting tools that predict uncertainty and extremes in weather and power generation, only about a third are making use of such tools. To address the barriers, also found in Work Stream 6, an evidence-based roadmap was developed in order to coordinate technical and institutional changes [2]. Work Stream 9, Recommended Practice and standardisation, develops and updates standards and recommended practices for renewable energy forecasting in collaboration with IEC and other IEA tasks. At present a standard, IEC TS63531, Evaluation of Renewable Energy Forecasting [9], is under development with the IEC Sub-Committee 8A Working Group 2 and is expected to be finalised in 2027. The contribution from IEA Wind Task 51 and IEA PVPS Task 16 is to transform knowledge collected from international expert panels within IEA and published as Recommended Practice [6] and PV- Handbook [7] into an international standard in collaboration with the IEC – also to overcome some of the barriers that were identified in the Work streams 5, 6, and 8.

## 3 IEA Wind Task 25/63 on Grid Integration

The objective of Task 25/63 is to provide information and promote knowledge exchange to facilitate the highest economically feasible shares of wind energy in power systems worldwide. While wind in power system is the main focus, the scope also covers solar power as well as links to the wider energy system. Building on the work of Task 25 (*Design and Operation of Energy Systems with Large Amounts of Variable Generation*, 2006-2024), Task 25/63 collects and filters information on the range of power system impacts as well as real-world experience including also mitigation of potential adverse impacts. The Task works towards commonly accepted methodologies to be applied in system impact studies for power and energy systems dominated by wind and solar energy. Its work emphasises how future power systems need to be adapted to enable operation at times dominated by wind and solar energy, and how wind power plants need to be adapted to power system needs.

Task 25/63 work is structured under four technical WPs. WP Planning addresses system planning aspects, including integrated system planning, energy system integration, and net zero emission studies. WP Operations covers system balancing, need for flexibility and options to provide flexibility, as well as modelling tool improvements such as methods to capture forecast errors. WP Stability deals with power system dynamics, including operation and stability of wind and solar dominated power systems, design and operational requirements for inverter-based resources, reliability services in wind and solar dominated power systems, as well as tool improvements. WP Markets focuses on market aspects, from the impact of wind and solar on markets to market reorganisation for high shares of renewables, including temporal, spatial and sectoral aspects as well as new tools and methods.

Results from Task 25/63 include enhanced international collaboration and coordination in the field of grid integration of wind and solar through collaboration with several international organisations and networks. National workshops are organised in conjunction with Task 25/63 meetings, and transmission system operators and other industry representatives are invited to join the meetings. In 2025, Task meetings were organised in Norway and Germany, in conjunction with a power market modelling workshop in Oslo as well as the annual Wind and Solar Integration Workshop in Berlin. Publications are planned as collaborative Task 25/63 articles or together with other TCP Tasks on several topics, such as Dunkelflaute events, resource adequacy, curtailment, flexibility options, representing distribution grids in power system wide modelling, negative market prices, and the impacts of long-term signals on short-term markets. A collaborative article published in 2025 explored the role of storage, transmission, and sector coupling in high renewable energy systems and concluded that optimal investment solutions have a mix of transmission and energy storage – at all levels of sector coupling [3]. A review article about net zero emission studies, published in 2026, recommended integrated planning across energy sectors, detailed operational modelling, coordinated infrastructure investment and medium- to seasonal-scale flexibility to ensure that net-zero pathways are technically feasible in real-world power systems [4].

Task 25/63 also plans to update previously published Task 25 fact sheets, targeted for non-power system specialist audience, as well as publishing guidelines for methodologies. Recommended Practices for Wind/PV Integration Studies (Edition 3) [8], in collaboration with IEA PVPS TCP and published in 2024, has been disseminated in several events and webinars, including Wind and Solar Integration Workshop WISO25 and Energy System Integration Group (ESIG) webinar (October, 2025).

## 4 Workshop on AI for Forecasting, Operation and Planning of Power Systems

The workshop *AI for Forecasting, Operation and Planning of Power Systems* took place on 27 April 2026 in Paris and was co-organised by MINES Paris – PSL, Réseau de Transport d’Électricité (RTE), and IEA Wind Tasks 51 and 25/63. It brought together approximately 150 participants in person, representing transmission and distribution system operators, meteorological services, forecast providers, research organisations, technology companies, European institutions and other stakeholders, with additional participants following the live stream. The programme covered the full chain from weather modelling and renewable-energy forecasting to operational decision support, optimisation and long-term system planning.

The workshop illustrated a notable evolution in the role of AI in energy systems. Machine learning is no longer considered only as a means to improve the accuracy of an individual forecast. It is increasingly being embedded throughout the decision chain: producing meteorological information, forecasting renewable generation and demand, anticipating congestion, suggesting corrective actions, accelerating optimisation, and supporting planning studies. At the same time, several presentations emphasised that critical infrastructures also pose other demands on the forecasting system than just high predictive performance. Operational value also depends on robustness, explainability, data availability, integration into existing workflows and, ultimately, the ability of human operators to understand and trust the resulting recommendations.

The policy context was introduced by **Hadrien Thebault (European Commission)**, who presented digitalisation as an important enabler and prerequisite for the twin green and digital transitions, and AI as a potentially important accelerator of the energy transition. At the same time, AI introduces new challenges, notably concerning the energy consumption of data centres. The European strategy presented at the workshop addressed the broader conditions needed to enable AI deployment in energy, including data, computing and experimentation infrastructures. This policy dimension was echoed later in the day by **Antonello Monti (RWTH Aachen University)**, who discussed European initiatives including AI.GRIDS, AI Factories and Testing and Experimentation Facilities (TEFs). AI.GRIDS, for example, aims at developing Pan-European foundation models for grid applications, exploiting the Common European Energy Data Space, Energy AI TEFs and European high-performance computing resources.

### *4.1 From forecasting accuracy to decision value*

Several presentations questioned the traditional separation between forecasting and the decisions made from forecasts. **Pierre Pinson (Imperial College London)** showed that contemporary forecasting already relies heavily on generic supervised-learning pipelines and that the next step is towards more flexible and “seamless” forecasting architectures. More importantly, AI can also be used directly in optimisation problems. Examples included learning electricity-market clearing and combining machine learning with classical mixed-integer optimisation for unit commitment. Rather than replacing optimisation entirely, promising approaches use AI to reduce the search space, warm-start solvers, identify variables that can be fixed, or otherwise accelerate an optimisation algorithm while retaining feasibility guarantees.

This represents a broader evolution from purely prediction-oriented AI towards AI designed around the actual needs of the energy system. Forecasting models have traditionally been developed and compared using statistical metrics such as RMSE or MAE, while their subsequent use in operational or market decisions has often been treated separately. However, the relationship between forecast accuracy and operational value is not necessarily straightforward. Different types of forecast errors may have very different consequences depending on system conditions, available flexibility, market rules and the decision horizon.

This message was reinforced by **Georges Kariniotakis (MINES Paris – PSL)** in the presentation on new directions in forecasting and optimisation. The proposed evolution of energy forecasting is towards models that are multi-purpose, seamless across horizons, value-oriented, resilient to missing data and extreme situations, privacy preserving and interpretable. A central point was that more accurate forecasts do not necessarily lead to better power-system decisions. Decision-focused learning therefore seeks to train forecasting models with respect to the downstream objective rather than exclusively against conventional prediction-error metrics. Such approaches may simplify increasingly complex chains linking meteorological models, power forecasts and optimisation while providing opportunities for scaling, enhanced edge intelligence and tighter integration of contextual information and human expertise.

The retrospective analysis of the Smart4RES project [10], presented by **Ricardo Bessa (INESC TEC)**, provided concrete examples of this transition. He showed a class of problems where it was not only important how uncertain a forecast is, but *when* an operator should act on it. For flexibility procurement, for example, an operator may have to decide whether to reserve a costly flexibility resource immediately or wait for a later and potentially improved forecast. The concept of a “meta-forecast” — forecasting the expected evolution of the forecast itself — was presented as one way of explicitly modelling this trade-off between uncertainty, timing, risk and cost. Smart4RES also explored data monetisation and forecast-data markets, as well as interpretability in optimisation under uncertainty.

Together, these presentations suggest that the next generation of forecasting systems will increasingly be evaluated not only according to predictive skill but also according to the value they create in downstream applications. This is particularly relevant for a weather-driven energy system, where forecasting uncertainty propagates through multiple decision processes, from reserve procurement and congestion management to electricity markets and asset operation.

### *4.2 AI moving into power-system operations*

The presentations from RTE and Enedis showed that AI applications are already spreading across many functions of network operators. **Michel Bena (RTE)** stressed that, for a transmission system operator, AI should primarily be viewed as a *decision-support tool rather than a decision maker*. Use cases included asset monitoring from images and inspection data, short-term time-series forecasting, identification of unobserved rooftop PV capacity, graph neural networks for power-flow and contingency-related applications, and transformer-based assistants for congestion management. In the latter application, an AI assistant can propose a small set of corrective actions together with contextual information, allowing the operator to retain responsibility for the final decision.

Graph-based representations are particularly relevant because real transmission grids undergo frequent topology changes due to contingencies, switching operations, new lines or busbar reconfigurations. Conventional neural-network structures assume a fixed input organisation, whereas graph neural networks can naturally incorporate network connectivity. The RTE presentation illustrated applications including tertiary voltage control, AC power-flow proxies and contingency screening. Such approaches illustrate the increasing importance of combining machine learning with representations that capture the physical structure of the power system.

At distribution level, **Pierre Cauchois (Enedis)** described a similarly broad portfolio of applications. AI applications include load and renewable generation forecasting, weather-related outage anticipation, climate adaptation, long-term network sizing, management of flexibility and distributed energy resources, and synthetic data generation.

The Enedis presentation also highlighted the organisational challenge of scaling AI. Moving from successful experiments to an industrial portfolio requires more than improving algorithms. Model drift, retraining, observability of data pipelines, data quality, infrastructure costs, regulatory compliance, explainability, cybersecurity and change management become increasingly important once models are incorporated into operational processes. The DSO perspective therefore showed that industrialising AI requires both technical capabilities and an organisational framework for selecting high-value applications, governing models and data, and ensuring responsible deployment.

Congestion management provided a further illustration of hybrid AI–optimisation approaches. **Adèle des Moutis (Artelys)** showed how the existing optimisation problem involves both continuous actions and discrete topological actions that create significant combinatorial complexity. Security analysis requires the identification of critical network elements, exploration of topological configurations and optimisation of linear remedial actions. The approaches presented combine acceleration of conventional calculations, including GPU-based DC load-flow computation, with the possibility of using foundation models to predict AC or dynamic security-analysis results. This illustrates an important trend running through the workshop: AI can complement optimisation and physical simulation rather than replace the underlying security-constrained logic.

### *4.3 AI is transforming the meteorological input*

One of the strongest technological trends addressed by the workshop was the rapid emergence of AI-based weather prediction (AIWP). **Mariana Clare (ECMWF)** presented ECMWF's Artificial Intelligence Forecasting System (AIFS), representing an important transition from experimental machine-learning weather models towards operational data-driven forecasting. The examples presented showed that AI forecasts can reach or exceed conventional numerical weather prediction skill for many variables and lead times, while offering much reduced computational requirements.

At the same time, important limitations remain, including the representation of local-scale structures and extremes. ECMWF's development roadmap therefore goes beyond replacing one global forecasting model with another. It includes additional Earth-system components, higher spatial and temporal resolution and the integration of observations. The open-source Anemoi framework [11] was also presented as a complete toolkit for developing data-driven weather models, illustrating how AIWP is becoming an ecosystem of models, data and software rather than a single forecasting product.

For energy applications, global forecast skill alone is insufficient. Wind and solar assets, transmission lines and local demand can be strongly affected by terrain and mesoscale conditions. **Irene Schicker (GeoSphere Austria)** presented a stretched-grid approach that retains the global context of AIFS while increasing resolution over a regional domain. The motivation is to move towards kilometre-scale information capable of better resolving gradients over complex terrain, local wind conditions and extremes of direct relevance to power-system operation.

The presentation also highlighted potentially important feedback from the energy sector to meteorology. SCADA measurements from wind farms and measurements available from grid infrastructure could constitute dense observation networks for future AI weather models. This reverses the conventional one-way relationship in which the energy sector is simply a consumer of meteorological forecasts: energy infrastructures could increasingly become sources of observations used to improve the meteorological models on which their own operation depends. Realising this opportunity, however, requires appropriate mechanisms for sharing data across institutional boundaries.

**Emmanuel Le Borgne (OneTech/TotalEnergies)** presented a complementary industrial perspective with an operational AI-driven framework connecting weather to energy-market applications. Weather affects renewable generation, demand, electricity prices, trading, asset management and risk. The presentation illustrated how AI-based weather modelling can consequently become part of an integrated weather-to-markets chain rather than remaining an external meteorological input.

Together, these presentations suggest that AIWP could substantially modify the traditional forecasting chain used in energy applications. Instead of a succession of independently developed numerical weather prediction, downscaling and power-conversion models, AI architectures may increasingly connect these stages or allow them to share representations. At the same time, energy applications will continue to impose specific requirements concerning spatial resolution, extremes, uncertainty and temporal consistency that are not necessarily captured by generic meteorological performance indicators.

### *4.4 AI for planning and adequacy*

AI is also beginning to influence longer-term system studies. **Matti Koivisto and Alexandre Mathieu (DTU)** demonstrated the integration of AI weather prediction into the CorRES renewable-energy simulation framework [12]. In contrast to purely stochastic representations of forecast errors, AIWP makes it possible to generate errors consistently from the underlying weather dynamics across large numbers of locations. Preliminary results showed spatial differences in wind forecast errors and, importantly, weather-driven spatio-temporal error correlations.

This opens new perspectives for planning and adequacy studies. Conventional long-term assessments may use perfect foresight or simplified statistical descriptions of renewable forecast errors. These assumptions can omit weather-dependent characteristics of errors and their spatial and temporal correlations. By combining AIWP with renewable-energy simulation, more realistic sequences of forecast and production information can potentially be propagated through models of balancing, flexibility, adequacy and market operation. AI-based weather modelling may therefore improve not only computational performance but also the physical representativeness of long-term energy-system studies.

The DTU presentation also identified other computationally demanding areas where AI/ML could play a role, including high-resolution weather downscaling and the modelling of large-scale wind-farm wakes. These applications become particularly challenging in planning because many possible infrastructure configurations must be assessed over long periods of weather data. AI-based surrogate models may make it feasible to retain more spatial and physical detail while exploring a much larger number of scenarios. The question of extending such approaches to climate projections was also identified as an important future research direction.

A complementary planning perspective was presented by **Álvaro Porras Cabrera (EPRI Europe)**. Production-cost models are at the core of power-system operation and planning, but their computational requirements increase rapidly when multiple weather years and forced-outage samples are considered. Conventional solutions therefore often introduce simplifications and assumptions that reduce computational load but can lead to inaccuracies or long study times. EPRI investigated whether AI could instead learn recurring operating patterns and predict variables that facilitate subsequent optimisation. The objective is not simply faster computation: acceleration could allow planning studies to include a larger number of scenarios and more operational detail.

The associated EPRI competition provided a quantitative illustration. In a first unit-commitment challenge involving 51 assets and 504 three-day demand scenarios, the highest-ranked approaches reached approximately 99% of the traditional-tool accuracy, with average solution times of around 6–10 seconds for the leading participants, compared with approximately 90 seconds for traditional optimisation. Importantly, many approaches were hybrid: machine-learning architectures were combined with optimisation-based repair, variable fixing, warm starts or mixed-integer optimisation to maintain solution quality and feasibility. These results again reinforce one of the workshop's recurring messages: a promising role for AI is to enhance and accelerate established optimisation methods rather than necessarily replace them.

### *4.5 Trust, testing and collaboration as prerequisites for deployment*

The question of trustworthy deployment cut across virtually all sessions. **Alberto Dognini (EPRI Europe)** presented the AI-EFFECT initiative [13] and stressed that utilities are high-reliability organisations and that AI solutions face demanding requirements concerning safety, cybersecurity, transparency, validation and regulatory compliance. At the same time, AI developers often lack access to realistic datasets and detailed knowledge of utility use cases, while utilities may develop similar solutions independently in organisational and data silos.

AI-EFFECT addresses this gap through a European Testing and Experimentation Facility in which AI applications can be developed, tested and validated using distributed datasets, models, simulators and testing infrastructures. Its federated architecture combines a virtual central platform with distributed nodes offering use-case-specific data and simulation capabilities. Users can access training data and submit models for secure testing and validation, while the architecture is intended to support interoperability, scalability and secure data exchange. This type of infrastructure is particularly relevant to the energy sector because operational datasets cannot simply be pooled into unrestricted central repositories.

This federated approach reflects a broader message from the workshop: **access to data may become as decisive as progress in algorithms**. Energy companies and power-system operators possess large volumes of operational data, but confidentiality, cybersecurity, heterogeneity and institutional boundaries limit their circulation. Federated and confidentiality-preserving approaches offer an alternative in which models can be developed collaboratively without requiring unrestricted exchange of raw data. This is particularly relevant for forecasting and foundation models, where increasing the diversity and quantity of training data can improve generalisation.

RTE formulated similar requirements around explainability, auditability, robustness and security. Open data and open-source tools were presented as mechanisms for reproducibility, peer review and faster shared progress. This is particularly important in power systems, where a lack of accessible, representative datasets has historically limited both benchmarking and the ability to compare approaches across institutions.

Collaboration therefore emerged as one of the most important requirements for future progress. **Antonello Monti (RWTH Aachen University)** placed this issue in the wider context of emerging collaborative communities around AI for energy. Initiatives such as GridFM [14] and AI.GRIDS [15] aim to avoid fragmented, use-case-specific development by creating reusable models, infrastructures and expertise across utilities, research organisations and technology providers. AI.GRIDS identifies applications ranging from grid forecasting and power-flow learning to congestion and voltage management, technical knowledge management and vision-based asset monitoring. Its approach recognises that these applications share underlying requirements for grid-topology, time-series and textual data and may therefore benefit from economies of scale associated with foundation models.

At the same time, collaboration raises questions of data sovereignty. The principles presented for AI.GRIDS include sharing data and models through the Common European Energy Data Space, exploiting resources from Energy AI TEFs, and training foundation models using European AI Factories and EuroHPC resources. **Antonello Monti** concluded that European sovereignty is a critical aspect of AI for power grids and that cooperation is essential for achieving effective deployment, while sensitive data can remain decoupled from international scientific collaboration.

The international perspective was completed by **Jacques Warichet (IEA)**, who presented insights and learnings on AI for transmission and distribution networks. The motivation is particularly strong as grids increasingly become a bottleneck in the energy transition and power-system operation becomes more complex with distributed generation and a wider range of flexibility resources. The IEA analysis showed that AI adoption by electricity network operators is advancing but remains uneven.

The expert dialogue reported by the IEA highlighted three particularly relevant lessons for future deployment: keeping humans in the loop should be considered an adoption strategy rather than a compromise; regulation can act either as an enabler or as a barrier; and the value created by AI cannot be demonstrated if it is not systematically measured. These observations complement the technical results presented throughout the workshop. Successful AI deployment is not determined solely by model accuracy or computational speed, but by whether solutions create measurable operational value while satisfying the reliability, transparency and governance requirements of electricity-system operators.

Overall, the workshop showed a convergence between the research agendas of Tasks 51 and 25/63. AI weather prediction, renewable-energy forecasting, operational decision support and long-term system planning can no longer be considered independently. Forecasts increasingly need to be evaluated by the decisions they enable, while operational AI must preserve physical feasibility, system security and human oversight. AI weather models are simultaneously creating new possibilities for both short-term forecasting and long-term system studies, while hybrid AI–optimisation approaches can make increasingly complex operational and planning problems computationally tractable.

At the same time, the presentations demonstrated that the transition from successful AI demonstrations to large-scale operational deployment creates a second set of challenges around data access, testing, interoperability, cybersecurity, explainability and governance. Addressing these issues will require common benchmarks, testing infrastructures, confidentiality-preserving data-sharing mechanisms and collaboration between meteorological organisations, system operators, technology providers and research institutions. The discussion therefore points towards an evolution from isolated AI models towards **integrated, trustworthy and collaborative AI-based decision-support systems spanning the complete weather-to-energy value chain**.

In keeping with the IEA open-access approach, the Proceedings of the workshop (presentations) are publicly available at [16].

## 5 Conclusion

The largest global stakeholder group in renewable power forecasting is the IEA Wind Task on Forecasting. Its members collaborate on topics ranging from improving weather forecasts to selecting forecast systems and making decisions under forecast uncertainty. Task 25/63, formerly known as Task 25, is one of the longest-running IEA Wind Tasks and addresses the grid integration of variable renewables. Together, the Tasks provide an international platform for collaboration on AI, forecasting and system integration. The collaboration with the IEA PVPS Task 16 has been a valuable collaboration in order to join forces on Renewable Energy Integration and Forecasting rather than separating wind energy from solar energy research and development, as almost no country today focuses on only one of the renewable energy sources and these two interact strongly within power systems.

The common workshops bring together experts that often do not interact and – besides new contacts – always establish new ideas and plans on how to overcome barriers. The open access policy of IEA to publish all results developed under the IEA Collaboration Programme – for IEA Wind Task 51 on their web page and a YouTube channel "*IEAWindForecasting*" – has an important effect on the dissemination of results on an international level. It includes learnings and teachings from the first movers to the advanced technology to the developing countries with equal access to the knowledge**.**

## 6 Acknowledgements

We acknowledge the support of the IEA Wind Task 51 and 63 members and the contributors to the workshop. Some authors were supported by EUDP 134252-555572 ‘IEA Wind Task 51 Forecasting Dansk Konsortie Fase II’ and by PEPR TASE projects Fine4CAST (ANR Grant No 22-PETA-0008) and AI.NRGY (ANR Grant No 22-PETA-0004) both funded under the France 2030 initiative. RTE is acknowledged for supporting this workshop.

We acknowledge the Scientific Committee of the Workshop:

- Georges Kariniotakis, Mines Paris – PSL (FR)
- Gregor Giebel, DTU (DK)
- Hannele Holttinen, Recognis/VTT (FI)
- Kevin Bellinguer, RTE (FR)
- Ricardo Bessa, INESC TEC (PT)
- Pierre Pinson, Imperial College (UK)
- Irene Schicker, Geosphere (AT)
- Sukanta Basu, Univ. Albany (US)